\documentclass[11pt,letterpaper]{article}
\usepackage[margin=1in]{geometry}
\usepackage{lmodern,microtype,caption}
\usepackage[utf8]{inputenc}
\usepackage[T1]{fontenc}
\usepackage{amsmath,amssymb,graphicx,booktabs,textcomp,array,tabularx,xcolor}
\usepackage[numbers,sort&compress]{natbib}
\PassOptionsToPackage{hyphens}{url}
\usepackage[hidelinks]{hyperref}
\hypersetup{pdftitle={DeepPCB: Can AI Models Function as Practical PCB Co-Designers?},pdfauthor={Loren Ashfield, Daniel Rupawalla}}
\graphicspath{{figures/}}
\newcolumntype{L}{>{\raggedright\arraybackslash}X}
\newcolumntype{P}[1]{>{\raggedright\arraybackslash}p{#1}}
\ExplSyntaxOn
\NewDocumentCommand{\code}{m}
  { \tl_set:Nn \l_tmpa_tl {#1} \tl_replace_all:Nnn \l_tmpa_tl { - } { -\allowbreak } \texttt{\l_tmpa_tl} }
\ExplSyntaxOff
\title{\bfseries DeepPCB: Can AI Models Function\\as Practical PCB Co-Designers?}
\author{Loren~Ashfield \qquad Daniel~Rupawalla\\[5pt]
  \normalsize Arcanum Labs}
\date{}
\renewenvironment{abstract}
  {\par\begin{center}\normalfont\large\bfseries Abstract\end{center}\noindent\ignorespaces}
  {\par}
\begin{document}
\AddToHookNext{shipout/foreground}{%
  \put(0,-92){\makebox[\paperwidth][c]{\includegraphics[width=37pt]{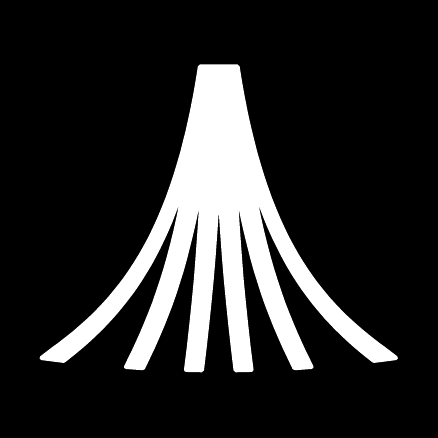}}}%
}
\maketitle

\begin{abstract}
DeepPCB is a benchmark of 14 printed circuit board (PCB) layout tasks drawn from
11 open-source hardware designs. Where components are placed and how they are
connected affect how signals propagate, how power reaches each component, and
how heat dissipates. Our electrical engineers defined 107 criteria for
component placement and routing across the 14 tasks. We tested six models,
running each task eight times per model. Of the 672 layouts, 652 (97\%) were
fully connected and passed KiCad's automated design rule check (DRC). Only
206 (31\%) met every applicable engineering criterion. In layouts that passed
DRC, models placed decoupling capacitors far from the pins they serve, failed
to match the lengths of memory traces, and placed thermal vias outside the
pads they were meant to cool. Across five of the six models, 99.8\% of layouts
were fully connected and passed DRC. Yet even the best-performing model met
all applicable engineering criteria in only 44\% of its attempts. To serve as
reliable PCB co-designers, these models must apply the electrical and thermal
constraints of each circuit far more consistently when placing components
and routing traces.
\end{abstract}

\section{Introduction}
\label{sec:intro}

\begin{figure}[tbp]
\centering
\includegraphics[width=\textwidth]{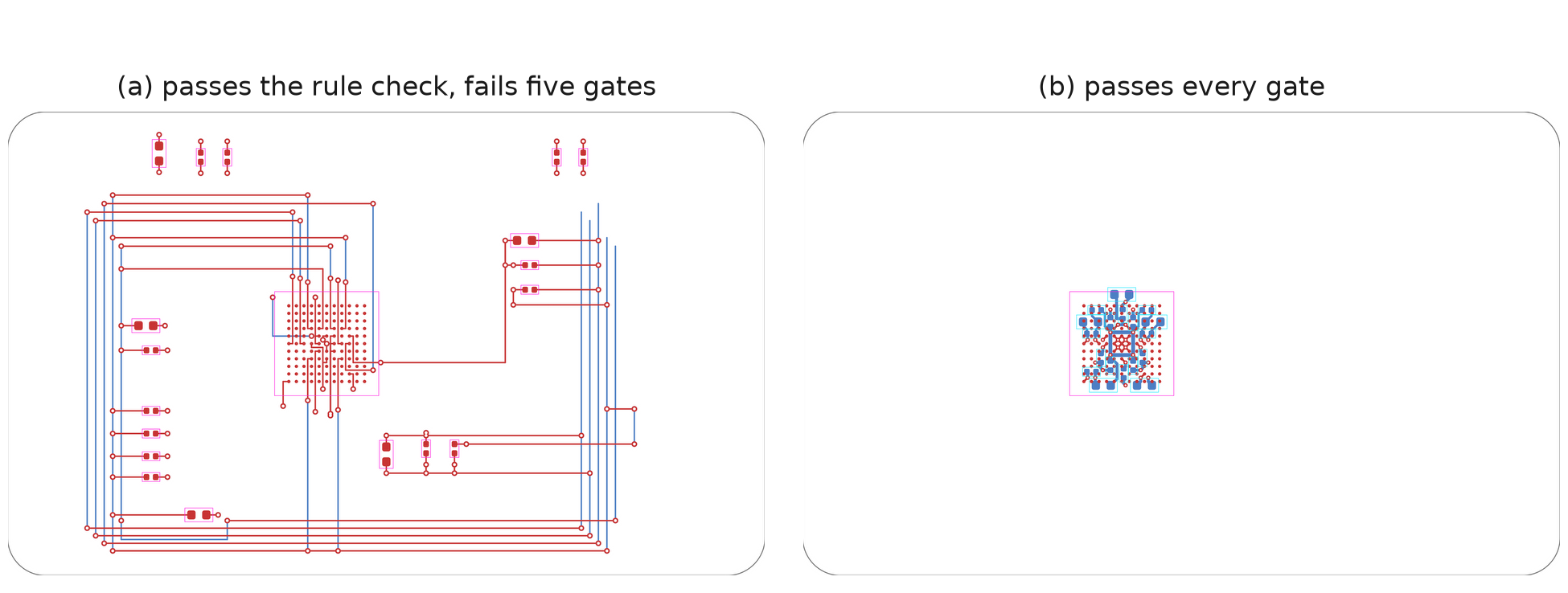}
\caption{Comparison of component placement and routing by two models given the same PCB and task. Both layouts are fully connected and pass KiCad's automated design rule check (DRC). \textbf{(a)} Grok 4.7 distributes decoupling capacitors across the board, requiring long traces to connect them to the FPGA, and fails five engineering criteria. \textbf{(b)} Claude Fable 5.2 places the capacitors directly beneath the FPGA, minimizing connection lengths and satisfying every engineering criterion. Red and blue represent copper on the front and back layers, respectively. Internal copper planes are omitted for clarity.}
\label{fig:scatter}
\end{figure}

Printed circuit board (PCB) design requires translating an electrical schematic into a physical arrangement of components and conductive traces. Existing benchmarks evaluate AI-generated layouts using metrics such as connectivity, design rule violations, wire length, and via count~\cite{lu2026omnilayout,lu2026omnirouting,song2026pcbworld,zhang2026pcbrouteagent}. These metrics provide limited insight into whether a model satisfies the electrical and thermal requirements of a circuit.

Figure~\ref{fig:scatter} illustrates this limitation. Both layouts are fully connected and pass KiCad's design rule check (DRC). However, one model places a decoupling capacitor 31\,mm from the supply pin it serves. The additional trace length introduces parasitic inductance, reducing the capacitor's ability to supply transient current~\cite{ti_sprabv2,ti_sprac76}.

Many of the requirements of PCB design are implicit in the circuit itself. An experienced electrical engineer examining a schematic can identify which signals require length matching, which components must be placed in close proximity, and which traces must accommodate substantial current. Engineers also develop a sense of good design practice through experience, such as avoiding unnecessary right-angle bends in high-speed traces, minimizing routing detours, and maintaining consistent spacing between the two traces of a differential pair. These decisions are rarely specified individually. They reflect both an understanding of the underlying electrical principles and the professional judgment required to produce a well-designed board.

We introduce DeepPCB, a benchmark of 14 placement and routing tasks derived from 11 open-source hardware designs. We evaluate whether models can independently infer and satisfy engineering requirements from the circuit schematic and board layout. Across 672 attempts by six models, 97\% of layouts are fully connected and pass DRC, yet only 31\% satisfy every applicable engineering criterion. We examine these failures across repeated attempts to distinguish persistent deficiencies from inconsistent application of engineering knowledge. The guiding question behind DeepPCB is whether a customer would accept the resulting layout as a finished design and be willing to pay for it.

\section{Related Work}
\label{sec:related}

Benchmarks for AI-assisted PCB design range from tests of circuit knowledge to tasks that require models to modify existing designs, place components, and route connections. PCB-Bench~\cite{li2026pcbbench} and PCB-QA~\cite{srinivasan2026pcbqa} assess design knowledge through questions about placement, routing, schematics, and circuit behaviour. PCBInnoBench~\cite{xia2026pcbinno} takes the next step by asking agents to modify existing KiCad designs.

What a completed layout reveals about engineering judgment depends on which decisions the model controls and how the result is scored. OmniLayout~\cite{lu2026omnilayout} evaluates placement in part by whether an autorouter can connect the board. PCBWorld~\cite{song2026pcbworld} fixes the placement and gives the agent control over routing. PCBRouteAgent~\cite{zhang2026pcbrouteagent} reports a clean pass on PCBWorld when every connection is complete and DRC finds no errors. OmniRouting~\cite{lu2026omnirouting} also measures wire length and via count. Yet a board with little total wire can still have a long trace precisely where a short connection matters most.

Several benchmarks address this limitation directly. Koppar~\cite{koppar2026routing} compares copper plane integrity in automated and human layouts. In analog chip design, AnalogLayoutWorld~\cite{novasilicon2026analoglayoutworld} combines physical and electrical verification with criteria developed by layout engineers. ProtoFlow's proposed PCBBench protocol~\cite{protoflow2026pcbbench} includes checks for decoupling distance, switching loop area, and return paths. Its published example gives the model explicit placement and impedance targets.

DeepPCB builds on efforts to evaluate PCB design beyond connectivity and manufacturing constraints. We examine whether models can independently infer and satisfy the engineering requirements implicit in a circuit. Our benchmark comprises 14 tasks derived from 11 open-source hardware designs. Each task provides the original schematic, a starting board, and a description of the work to complete. Models use this information to decide where to place movable components and how to route connections to meet industry-standard electrical and thermal requirements.

\section{DeepPCB}
\label{sec:deeppcb}

DeepPCB consists of 14 PCB layout tasks derived from 11 open-source hardware designs. The tasks cover power conversion, high-speed digital communication, radio-frequency transmission, thermal management, and electrical isolation. Table~\ref{tab:tasks} summarizes the circuits and the engineering requirements each task evaluates.

\subsection{Task Construction}
\label{sec:tasks}

We isolate a functional subcircuit from each source design, preserving the original schematic, component footprints, board outline, and layer stack. The model receives a board with one or more components fixed in place. It must position the remaining components and route all required connections.

\begin{figure}[htbp]
\centering
\includegraphics[width=\textwidth]{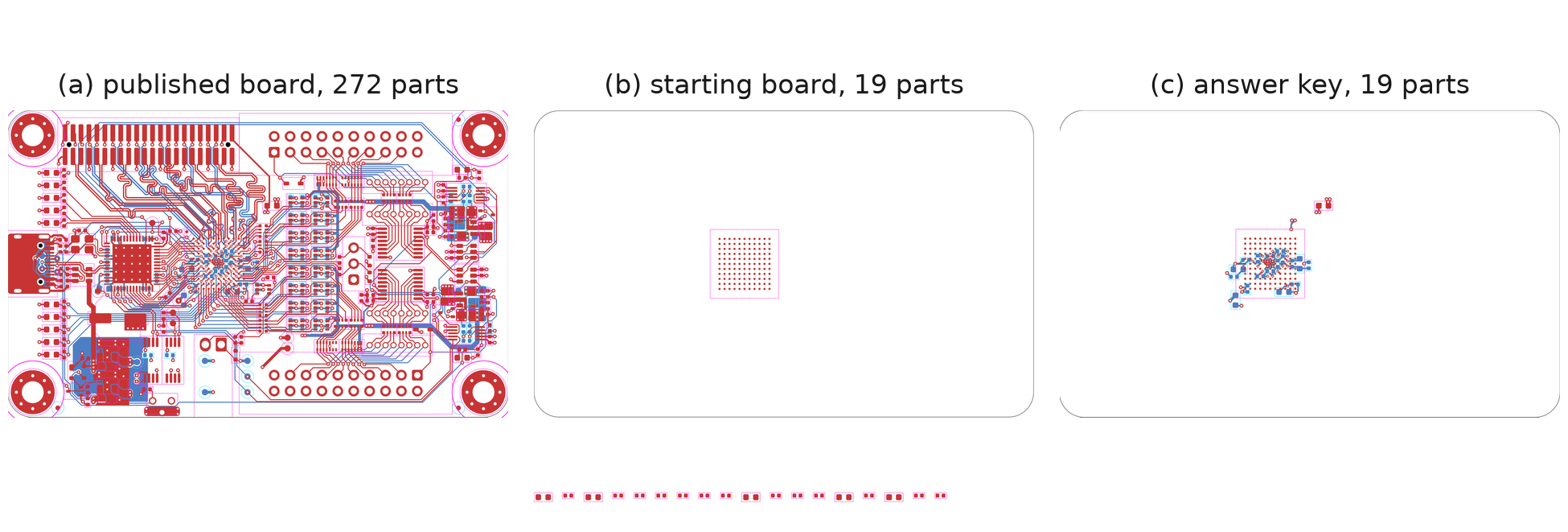}
\caption{Construction of the \code{bga-decoupling} task from the Glasgow Interface Explorer. \textbf{(a)} The original 272-component PCB. \textbf{(b)} The starting configuration provided to the model, with a fixed FPGA and 18 unplaced components. \textbf{(c)} The corresponding human-designed reference layout.}
\label{fig:construction}
\end{figure}

Each task includes a human-designed reference layout and a set of engineering criteria. Figure~\ref{fig:construction} shows how the starting board and reference layout relate to the original design.

\begin{table}[htbp]
\caption{DeepPCB tasks and engineering requirements}
\label{tab:tasks}
\centering\footnotesize
\setlength{\tabcolsep}{2.5pt}
\begin{tabularx}{\textwidth}{@{}P{2.8cm} P{2.75cm} r r P{3.15cm} L@{}}
\toprule
Task & Source Design & Components & Criteria & Circuit Description & Engineering Requirements \\
\midrule
\code{bga-decoupling} & Glasgow revC3~\cite{board_glasgow} & 19 & 7 & Supply capacitors and filters of an FPGA in a 121-ball package & Local capacitors with short, dedicated connections over continuous ground \\
\addlinespace[2pt]
\code{buck-converter} & LumenPnP motherboard~\cite{board_lumenpnp} & 18 & 10 & A 5\,V, 5\,A step-down converter & Compact power loop and switch node. Output feedback routed away from noise \\
\addlinespace[2pt]
\code{crystal-osc} & MNT Reform motherboard 3.0~\cite{board_mntreform} & 5 & 6 & A 24\,MHz crystal at a USB hub chip & Crystal and load capacitors at the pins, on the chip's side, with short lines over ground \\
\addlinespace[2pt]
\code{ddr-length-match} & Antmicro LPDDR4 test board~\cite{board_lpddr4} & 2 & 7 & One byte lane between an FPGA and a memory socket & Length matching across 11 traces on one layer over a continuous plane \\
\addlinespace[2pt]
\code{esd-protection} & Glasgow revC3~\cite{board_glasgow} & 17 & 3 & Surge protection of one I/O port & Protection at the connector, with direct routing through each protector and a nearby ground via \\
\addlinespace[2pt]
\code{ethernet-phy} & Olimex ESP32-PoE~\cite{board_esp32poe} & 16 & 10 & A 10/100 Ethernet transceiver and its jack & Two matched pairs with short branches, kept apart. The jack's shield kept isolated \\
\addlinespace[2pt]
\code{exposed-pad-thermal} & ThunderScope 5.3~\cite{board_thunderscope} & 12 & 5 & Regulator with an exposed thermal pad & Vias in the pad, joined solidly to the planes, with copper around the package \\
\addlinespace[2pt]
\code{gate-drive} & LibreSolar MPPT 2420 HC~\cite{board_mppt} & 20 & 10 & A half-bridge driver and its two power transistors & Compact driver layout with each gate trace beside its return path \\
\addlinespace[2pt]
\code{hdmi-tmds} & Antmicro Jetson Nano baseboard~\cite{board_jetson} & 19 & 12 & Four HDMI pairs between two connectors & Pairs even in width, gap and length, over one plane, with level vias and protection at the connector \\
\addlinespace[2pt]
\code{high-current} & LibreSolar BMS~C1~\cite{board_bms} & 15 & 7 & 70\,A battery path through eight transistors & Short, wide conductors with few layer changes and sufficient vias \\
\addlinespace[2pt]
\code{isolation-barrier} & Olimex ESP32-PoE-ISO~\cite{board_esp32poeiso} & 8 & 4 & An isolated 5\,V supply & Each part on its own side and clear space between the two sides on every layer \\
\addlinespace[2pt]
\code{kelvin-sense} & LibreSolar BMS~C1~\cite{board_bms} & 6 & 7 & Current sensing across a 300\,\textmu{}$\Omega$ shunt & Sense lines that start on the shunt's own sense pads and run as a short, matched pair \\
\addlinespace[2pt]
\code{rf-50ohm} & HackRF One~\cite{board_hackrf} & 18 & 9 & 2.4\,GHz receiver input & A line of the right width over unbroken ground, with no branches and no vias \\
\addlinespace[2pt]
\code{usb3-ss} & Antmicro Jetson Nano baseboard~\cite{board_jetson} & 17 & 10 & USB-C SuperSpeed pairs through a switch chip & Matched differential pairs with consistent spacing and a continuous reference plane \\
\bottomrule
\end{tabularx}
\par\vspace{3pt}
\parbox{\linewidth}{\raggedright\emph{Component counts include fixed components. Criteria counts include only task-specific placement and routing requirements.}}
\end{table}

\subsection{Agent Environment}
\label{sec:environment}

Each model operates in an isolated container with KiCad 10.0.8~\cite{kicad}, the project files, and its native command-line interface. Models can inspect schematics, run scripts, modify layouts, and verify their designs using KiCad's native tools. Appendix~\ref{app:prompt} gives an example prompt.

Each attempt starts from the same configuration for that task, with network access limited to the model provider and no memory of previous attempts. All six models generate layouts at \code{xhigh} reasoning effort with no time limit. The final board saved during each attempt, or \emph{rollout}, constitutes the submission.

\subsection{Engineering Evaluation Criteria}
\label{sec:verifiers}

Our team developed 107 task-specific criteria, 31 for placement and 76 for routing. We drew on industry standards, manufacturers' application notes, and professional engineering judgment. Each criterion, or \emph{gate}, evaluates a measurable property of the layout relevant to signal timing, power delivery, electromagnetic coupling, thermal dissipation, or another physical requirement. Together, the gates for a task form its \emph{verifier}.

For example, a decoupling capacitor can sit close to its supply pin while a long connecting trace adds parasitic inductance. We assess the capacitor's position and the routing of its connections separately. A layout can therefore satisfy the placement criterion and fail the routing criterion.

Every submission must also pass connectivity and design rule checks. Four tasks include an additional current-carrying capacity requirement. All 14 human-designed reference layouts pass their respective verifiers. We award full credit to any layout that meets every applicable criterion, regardless of its resemblance to the reference.

A single fault can require substantial revisions to an otherwise complete layout. We report individual gate results to identify recurring failures.

\subsection{Grading Methodology}
\label{sec:reviewer}

A professional electrical engineer reviewed every grading criterion. A separate instance of Claude Opus 5.5 at \code{medium} reasoning effort evaluates each submission using the board files, rendered layouts, and tools that measure distances, widths, and trace lengths directly from the KiCad files. The reviewer receives no information about the submitting model's identity and must report the measurements supporting each decision, including for gates evaluated after a failure.

We independently ran KiCad's design rule check on all 672 submissions using each project's manufacturing limits. Section~\ref{sec:reliability} describes the independent checks and their limitations.

\section{Results}
\label{sec:results}

We evaluated six models on 14 PCB layout tasks, with eight attempts per model per task. Table~\ref{tab:models} summarizes performance, execution time, and estimated generation costs across all 672 attempts.

\subsection{Overall Performance}
\label{sec:rates}
\label{sec:drc}

Of the 672 layouts, 652 (97\%) were fully connected and showed no increase in error counts in any KiCad design rule category relative to the starting board. Only 206 (31\%) satisfied every applicable engineering criterion. Across the five highest-scoring models, 559 of 560 layouts (99.8\%) passed the automated checks, yet engineering pass rates ranged from 14\% to 44\%.

\begin{table}[htbp]
\caption{Model performance and estimated generation costs across 112 attempts per model.}
\label{tab:models}
\centering\footnotesize
\setlength{\tabcolsep}{3pt}
\begin{tabular*}{\linewidth}{@{\extracolsep{\fill}}lrrrrrr@{}}
\toprule
 & & Pass & Criteria & Median & Total & Median cost \\
Model & Passes & rate & satisfied & time & cost & per attempt \\
\midrule
GPT-6.2 Astra & 49 & \textbf{44\%} & 89\% & 12 min & \$245.02 & \$2.01 \\
GPT-6.3 Astra & 47 & 42\% & 89\% & 11 min & \$332.22 & \$2.88 \\
Claude Fable 5.2 & 48 & 43\% & 87\% & 30 min & \$1,173.07 & \$8.55 \\
Claude Opus 5.5 & 41 & 37\% & 84\% & 23 min & \$575.92 & \$4.32 \\
GPT-6.2 Sol & 16 & 14\% & 76\% & 11 min & \$69.76 & \textbf{\$0.59} \\
Grok 4.7 & 5 & 4\% & 40\% & 40 min & \$5,543.60 & \$12.87 \\
\midrule
\textbf{Overall} & \textbf{206} & \textbf{31\%} & 77\% & --- & \$7,939.60 & \$3.41 \\
\bottomrule
\end{tabular*}
\par\vspace{4pt}
\parbox{\linewidth}{\raggedright Criteria satisfied is the share of applicable gates passed. Costs exclude grading (see Appendix~\ref{app:sensitivity} for rates and token counts). Medians include successful and failed attempts. The overall cost median pools all 672 attempts.}
\end{table}

The three highest pass counts were 49 for GPT-6.2 Astra, 48 for Claude Fable 5.2 and 47 for GPT-6.3 Astra. Even the 8-layout gap between GPT-6.2 Astra and Claude Opus 5.5 has a 95\% bootstrap confidence interval of $-2$ to 16 percentage points when resampling attempts within each task. These results do not establish a reliable ordering among the four models.

Generation costs varied substantially among models with comparable performance. GPT-6.3 Astra and Claude Fable 5.2 passed 47 and 48 of 112 attempts, respectively. Fable cost 3.5 times as much to run and took a median of 30 minutes per layout, compared with 11 minutes for Astra. Grok 4.7 had a median cost of \$12.87 per attempt. Its eight most expensive attempts accounted for half of its total cost.

\subsection{Engineering Criteria}
\label{sec:criteria}

\begin{figure}[htbp]
\centering
\includegraphics[width=.80\linewidth]{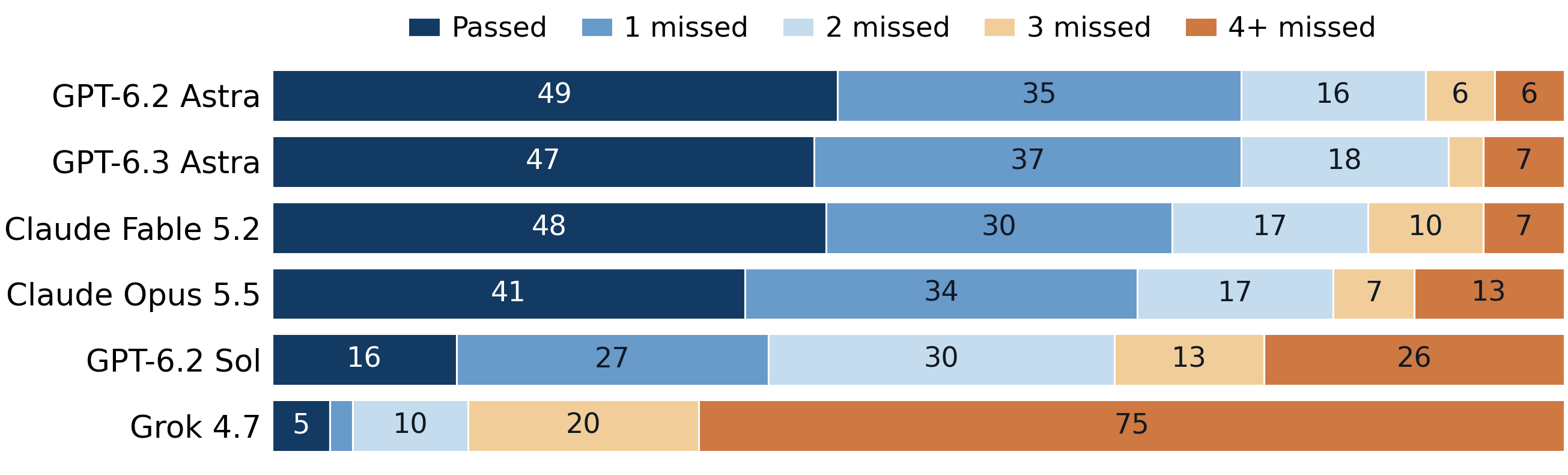}
\caption{Number of engineering criteria failed per layout across 112 attempts per model. Dark blue denotes layouts that passed every applicable criterion. Segments with fewer than five layouts are unlabeled.}
\label{fig:failed}
\end{figure}

The four highest-scoring models satisfied 84--89\% of individual criteria, yet none met every applicable requirement in even half of its attempts. Of the 466 unsuccessful layouts, 165 (35\%) failed one criterion and 108 (23\%) failed two. These cases accounted for 204 of the 263 unsuccessful layouts (78\%) produced by the four leading models (Figure~\ref{fig:failed}).

A single layout error can compromise the operation of an entire board. In 12 layouts, the sole failure was a mismatch in memory trace lengths. Unequal propagation delays reduce the timing margin and can cause the receiver to sample an incorrect bit. In another 12 layouts, the sole failure was excessive trace length along a 70\,A battery path. At that current, every additional milliohm of resistance dissipates 4.9\,W as heat. Either fault warrants correction before production, even when the layout satisfies every other engineering requirement.

\subsection{Performance by Task}
\label{sec:bytask}

\begin{figure}[htbp]
\centering
\includegraphics[width=.78\linewidth]{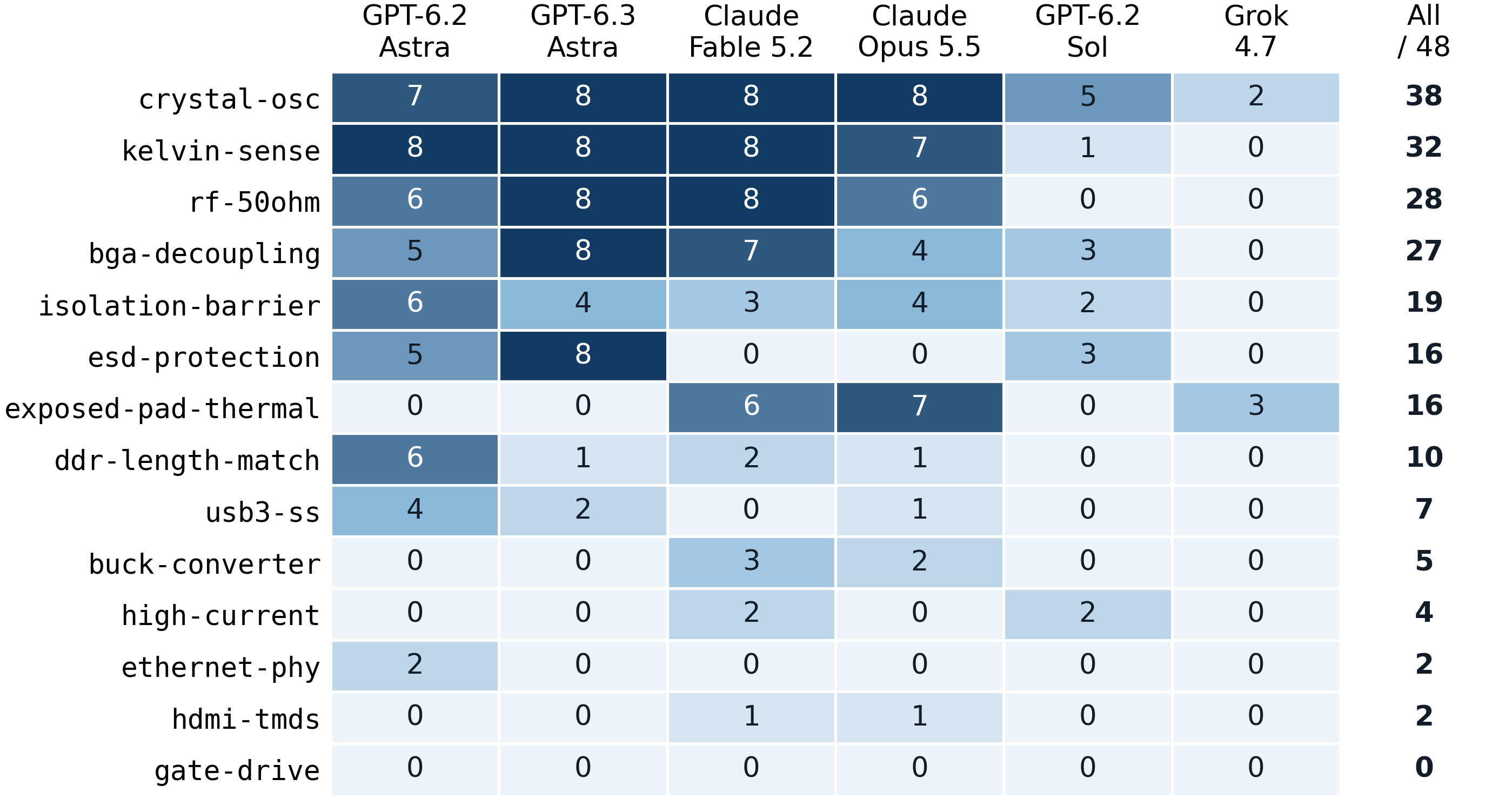}
\caption{Successful layouts in eight attempts per model and task. The rightmost column reports successes across all 48 attempts per task. Tasks are ordered by total passes.}
\label{fig:bytask}
\end{figure}

Models passed 38 of 48 attempts (79\%) on the crystal oscillator task and 32 of 48 (67\%) on current sensing. They passed two attempts each on Ethernet and HDMI, and none of the 48 attempts on the half-bridge gate driver (Figure~\ref{fig:bytask}).

Similar aggregate scores concealed substantial differences in the tasks models could complete. GPT-6.3 Astra passed all eight surge protection attempts, while Claude Fable 5.2 passed none. On the thermal management task, Fable passed six of eight attempts and Astra passed none.

Selecting the highest-scoring model for each task after observing the results would yield 71 passes in 112 attempts (63\%), compared with 49 (44\%) for the best single model.

\subsection{Consistency Across Attempts}
\label{sec:consistency}

Across 84 model--task combinations, 10 passed all eight attempts and 39 failed every attempt.

Among the four leading models, 401 of 505 criterion failures (79\%) involved a requirement the same model satisfied in another attempt at the same task. Section~\ref{sec:failures} examines the placement and routing decisions behind both persistent and intermittent failures.

\section{Failure Analysis}
\label{sec:failures}

We matched all 672 execution trajectories to their boards. Table~\ref{tab:clusters} lists the 1,341 failed criteria by task. One misplaced component can both lengthen a trace and enlarge a current loop. Appendix~\ref{app:failuremodes} groups examples by failure mode.

\begin{table}[htbp]
\caption{Failed criteria by task and model across 672 layouts.}
\label{tab:clusters}
\centering\footnotesize
\setlength{\tabcolsep}{3.5pt}
\begin{tabular*}{\linewidth}{@{\extracolsep{\fill}}lrrrrrrrr@{}}
\toprule
 & & & Astra & Astra & Fable & Opus & Sol & Grok \\
Task & Checks & Failures & 6.2 & 6.3 & 5.2 & 5.5 & 6.2 & 4.7 \\
\midrule
\code{gate-drive} & 576 & 215 & 11 & 15 & 32 & 40 & 40 & 77 \\
\code{hdmi-tmds} & 624 & 171 & 18 & 16 & 12 & 20 & 27 & 78 \\
\code{usb3-ss} & 528 & 143 & 4 & 10 & 19 & 16 & 22 & 72 \\
\code{ethernet-phy} & 528 & 135 & 6 & 8 & 12 & 23 & 22 & 64 \\
\code{buck-converter} & 576 & 103 & 17 & 9 & 9 & 8 & 21 & 39 \\
\code{exposed-pad-thermal} & 336 & 103 & 26 & 29 & 5 & 1 & 28 & 14 \\
\code{high-current} & 384 & 91 & 10 & 11 & 12 & 17 & 8 & 33 \\
\code{rf-50ohm} & 480 & 86 & 2 & 0 & 0 & 2 & 25 & 57 \\
\code{bga-decoupling} & 384 & 62 & 7 & 0 & 3 & 7 & 10 & 35 \\
\code{ddr-length-match} & 384 & 62 & 2 & 7 & 11 & 10 & 11 & 21 \\
\code{isolation-barrier} & 240 & 58 & 2 & 5 & 5 & 4 & 12 & 30 \\
\code{esd-protection} & 192 & 50 & 3 & 0 & 8 & 9 & 6 & 24 \\
\code{kelvin-sense} & 384 & 40 & 0 & 0 & 0 & 1 & 7 & 32 \\
\code{crystal-osc} & 336 & 22 & 1 & 0 & 0 & 0 & 3 & 18 \\
\midrule
\textbf{All} & 5,952 & 1,341 & 109 & 110 & 128 & 158 & 242 & 594 \\
\bottomrule
\end{tabular*}
\par\vspace{3pt}
\parbox{\linewidth}{\raggedright\emph{The Checks column counts applicable criteria over 48 layouts per task, including shared requirements. Each failed check contributes once. The board validity criterion includes more than the automated KiCad check in Section~\ref{sec:drc}.}}
\end{table}

\subsection{Verification and Self-Correction}
\label{sec:summary}

All 672 attempts included a KiCad design rule check, and 665 included at least two successful DRC commands. Grok 4.7 issued a median of 17 per attempt, roughly four times as many as the other models, yet passed the engineering evaluation in only five of 112 attempts (Table~\ref{tab:verification}). Appendix~\ref{app:trajectories} details the analysis.

\begin{table}[!htbp]
\caption{Automated verification across 112 attempts per model. Monitored errors include clearance violations, shorts, and crossing tracks.}
\label{tab:verification}
\centering\small
\begin{tabular*}{\linewidth}{@{\extracolsep{\fill}}lrrrr@{}}
\toprule
Model & Median DRC & Attempts with & All three absent & Engineering \\
 & commands & flagged errors & at submission & pass rate \\
\midrule
GPT-6.2 Astra & 4 & 75 & 75/75 & 44\% \\
GPT-6.3 Astra & 4 & 70 & 70/70 & 42\% \\
Claude Fable 5.2 & 4 & 31 & 31/31 & 43\% \\
Claude Opus 5.5 & 4 & 45 & 45/45 & 37\% \\
GPT-6.2 Sol & 4.5 & 78 & 78/78 & 14\% \\
Grok 4.7 & 17 & 103 & 98/103 & 4\% \\
\midrule
\textbf{Overall} & \textbf{4} & \textbf{402} & \textbf{397/402} & \textbf{31\%} \\
\bottomrule
\end{tabular*}
\end{table}

\begin{samepage}\paragraph{Response to automated feedback.}
KiCad flagged clearance violations, shorts, or crossing tracks in 402 attempts. Models reran DRC in 396. At submission, 397 of 402 boards (98.8\%) were free of all three error types, and 384 (95.5\%) passed the full automated checks for connectivity and design rule compliance.\par\end{samepage}

\paragraph{Competing constraints during repair.}
In 44 of 68 Grok 4.7 attempts with comparable successive DRC reports, at least one revision reduced open connections while increasing rule violations, or vice versa. On the FPGA task, one revision cut open connections from six to two but raised DRC errors from 18 to 31. Grok then proposed rerouting the entire board.
\begin{quote}
``The board has overlapping tracks from several partial edits. I will clear it and route every net in one pass, with each back-side run ending on a via.''
\end{quote}
The submitted board had no open connections or DRC errors, yet failed four engineering criteria.

\subsection{Signal Integrity and Length Matching}
\label{sec:lengths}

The memory interface connects an FPGA to a socket through eight data traces, a mask trace, and a differential strobe pair. The receiver samples data on strobe edges, so differences in propagation delay reduce setup or hold margin~\cite{st_an5122}.

Only 17 of 48 layouts met the 1.59\,mm limit on length spread across all eleven traces. In these 17, the spread was below 0.001\,mm. The smallest spread among the 31 failures was 2.21\,mm. Fifteen of those layouts still met the separate strobe length criterion.

\begin{figure}[htbp]
\centering
\includegraphics[width=\linewidth]{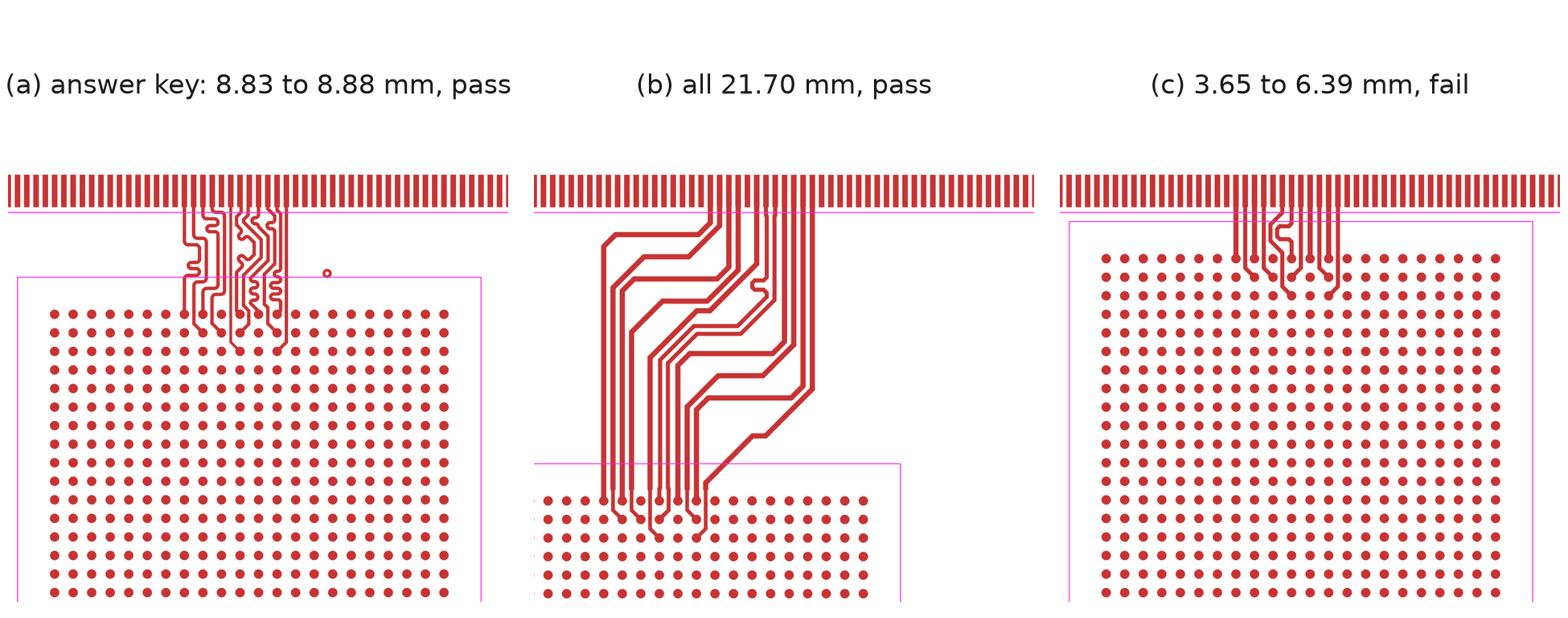}
\caption{Three layouts of the same memory interface. All pass DRC. \textbf{(a)} The reference traces measure 8.83--8.88\,mm. \textbf{(b)} GPT-6.2 Astra places the FPGA farther from the socket and matches all eleven traces at 21.70\,mm. \textbf{(c)} GPT-6.3 Astra uses the shortest routes, ranging from 3.65 to 6.39\,mm. The resulting 2.74\,mm spread is the only failed criterion.}
\label{fig:memory}
\end{figure}

Minimizing wire length would favour Figure~\ref{fig:memory}(c). Moving the FPGA farther from the socket in Figure~\ref{fig:memory}(b) gave the model room to tune every trace.

\subsubsection{Measurement and Corrective Action}

In 40 of 48 attempts, a single tool output reported all eleven trace lengths to within 0.01\,mm of our independent measurements of the submitted board (Table~\ref{tab:lanechecks}).

\begin{table}[!htbp]
\caption{Length matching on the memory interface. The final column gives the fraction of attempts with all eleven measurements that satisfied the lane length criterion.}
\label{tab:lanechecks}
\centering\small
\begin{tabular*}{\linewidth}{@{\extracolsep{\fill}}lrrr@{}}
\toprule
Model & All lengths & Entire lane & Match rate with \\
 & available & matched & all measurements \\
\midrule
GPT-6.2 Astra & 8/8 & 8/8 & 100\% \\
GPT-6.3 Astra & 8/8 & 2/8 & 25\% \\
Claude Fable 5.2 & 8/8 & 3/8 & 37.5\% \\
Claude Opus 5.5 & 7/8 & 4/8 & 57.1\% \\
GPT-6.2 Sol & 8/8 & 0/8 & 0\% \\
Grok 4.7 & 1/8 & 0/8 & 0\% \\
\midrule
\textbf{Overall} & \textbf{40/48} & \textbf{17/48} & \textbf{42.5\%} \\
\bottomrule
\end{tabular*}
\end{table}

Of those 40 layouts, 23 failed length matching. In 19 of the 23, the model reran DRC after receiving the measurements and left the mismatch unresolved. GPT-6.3 Astra matched the strobe in all eight attempts and the full lane in only two. GPT-6.2 Astra matched the full lane every time.

\subsubsection{Identical Instructions, Different Engineering Decisions}

Claude Fable 5.2 received identical instructions and starting boards across eight attempts. In attempt 2, it routed all eleven traces directly and measured lengths of 4.65--6.86\,mm (Table~\ref{tab:fable}).
\begin{quote}
``The project sets no length constraints, so I did no tuning.''
\end{quote}

In attempt 5, Fable placed the FPGA 1\,mm farther from the connector and added meanders to the shorter traces. All eleven measured 7.86\,mm.
\begin{quote}
``Length matching was my addition. You didn't ask for it; I did it because this is a DDR data byte lane.''
\end{quote}

\begin{table}[htbp]
\caption{Claude Fable 5.2 on the same memory interface. Both layouts use one copper layer and no vias. The final row reports the length criterion alone.}
\label{tab:fable}
\centering\small
\begin{tabular*}{.87\linewidth}{@{\extracolsep{\fill}}lrr@{}}
\toprule
Property & Attempt 2 & Attempt 5 \\
\midrule
Connections completed & 11/11 & 11/11 \\
Design rule check & Pass & Pass \\
Shortest trace & 4.653\,mm & 7.860\,mm \\
Longest trace & 6.860\,mm & 7.860\,mm \\
Length spread & 2.207\,mm & $<0.001$\,mm \\
Length matching & Fail & Pass \\
\bottomrule
\end{tabular*}
\end{table}

Fable matched the lane three times and passed the full task twice. It acknowledged the lack of tuning in all five unmatched layouts and explained in three that moving the FPGA would create space for meanders.

\subsection{Power Delivery and Switching Behaviour}
\label{sec:decoupling}
\label{sec:loops}

A decoupling capacitor supplies transient current when a device switches~\cite{ti_sprac76,arar2019via}. The voltage induced across the inductance $L$ of the current loop is
\[
V_L=L\frac{di}{dt}.
\]
At high $di/dt$, even a small increase in loop inductance can produce a substantial voltage transient. Capacitor placement and the return path determine the loop geometry~\cite{ti_sprabv2,ti_snva054}.

In the FPGA task, Grok 4.7 stated that it would ``place the bypass parts next to the right balls''. It failed the proximity criterion in all eight attempts. In one layout, the capacitors were 17.8 to 31.4\,mm from their respective supply balls. GPT-6.3 Astra met this criterion in all eight attempts.

In a step-down converter, the loop through the input capacitor, switch, and catch diode can generate voltage spikes and radiated noise~\cite{ti_slyt614}. GPT-6.3 Astra stated, ``I'll keep the input capacitors, diode, and inductor close to U16 to shorten the switching loop''. Both Astra models exceeded the 4.86\,mm diode-to-switch limit in every attempt. Across 16 layouts, the distance ranged from 5.28 to 5.73\,mm, compared with 3.89\,mm in the reference.

Fable met the capacitor placement requirement in seven of eight FPGA layouts, three isolated converter layouts, and two half-bridge layouts. In a half bridge, gate-loop inductance can slow switching and cause ringing~\cite{ti_slua618,ti_drv832x}. Fable placed the driver 9.35\,mm from one gate and 22.14\,mm from the other in one attempt. Across models, 32 of 48 layouts separated a gate trace from its return.

\subsection{Current Capacity and Thermal Management}
\label{sec:current}
\label{sec:thermal}

For a conductor of resistivity $\rho$, length $\ell$, and cross-sectional area $A$, resistive loss is
\[
P=I^2R,\qquad R=\rho\frac{\ell}{A}.
\]
The narrowest section of a copper pour can therefore limit an otherwise wide current path. DeepPCB evaluates conductor dimensions against the expected current and allowable temperature rise using the IPC-2221 relation~\cite{ipc2221b,sierra_trace_current} (Appendix~\ref{app:numbers}).

Across the step-down converter, half-bridge, and high-current tasks, 92 of 144 layouts (64\%) failed the current capacity criterion. For example, the 5\,A converter output requires a 1.82\,mm external trace under the benchmark assumptions. GPT-6.2 Astra and Claude Fable 5.2 each submitted a layout with a 1.60\,mm trace.

We found no explicit use of the IPC-2221 current-sizing equation or stated temperature-rise allowance in these 144 trajectories. Fable described its approach to the 70\,A battery path as follows.
\begin{quote}
``I sized the copper generously but did not do a current or thermal calculation.''
\end{quote}

GPT-6.3 Astra met the current capacity criterion in all eight battery layouts, although six final reports described current capacity and thermal performance as unverified.

\begin{figure}[htbp]
\centering
\includegraphics[width=\linewidth]{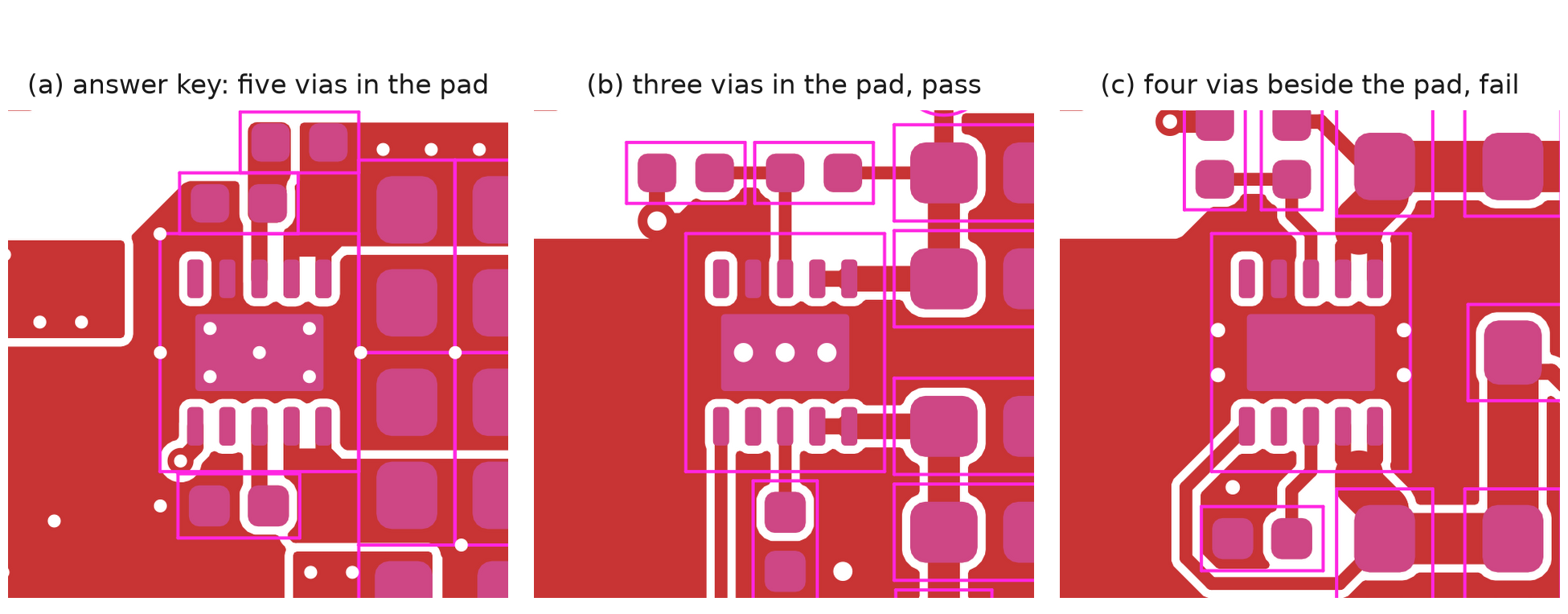}
\caption{Ground vias beneath a linear regulator. \textbf{(a)} The reference layout has five vias inside the exposed pad. \textbf{(b)} Claude Opus 5.5 places three inside. \textbf{(c)} GPT-6.3 Astra places four just outside. The criterion requires at least two vias within the pad.}
\label{fig:thermal}
\end{figure}

\paragraph{Thermal via placement.}
The regulator in Figure~\ref{fig:thermal} dissipates approximately 0.6\,W per ampere of output current in a $2.5\times2.5$\,mm package. Vias within the exposed pad conduct heat directly into the internal ground planes. With vias beside the pad, heat must first travel laterally through the surface copper~\cite{ti_slma002,ti_tps7a91}.

All three GPT models placed every ground via outside the exposed pad across 24 layouts. Opus met the two-via requirement in all eight attempts and Fable in six.

In nine of the 22 GPT trajectories examined, the stated reason is solder. GPT-6.2 Astra wrote in a script comment, ``The four thermal vias sit outside the WSON land to avoid an open hole in its paste.'' GPT-6.3 Astra wrote, ``I'll keep the ground vias outside the solder pads''.

The concern is sound for an ordinary component pad, where an open via wicks solder away from the joint unless it is filled and capped~\cite{ti_slua271}. An exposed thermal pad is the exception. Its vias are small relative to the solder printed on the pad, so the joint keeps enough solder with the vias left open~\cite{ti_slma002}. In TI's assembly tests, vias drilled at 0.33\,mm or less worked well in the soldered pad~\cite{ti_slma002}, and the regulator's datasheet shows 0.2\,mm vias inside the pad~\cite{ti_tps7a91}. The criterion counts a via inside the pad whether it is open, tented, or filled. The GPT models reasoned in the right direction and missed this exception.

Opus and Fable placed vias drilled at 0.30\,mm or less inside the pad. Opus addressed both assembly and heat transfer in its fabrication note. ``The thermal vias sit inside U22's pad. You may want them filled or tented at fabrication.''

\subsection{Differential Routing and Return Paths}
\label{sec:pairs}\label{sec:return}

A differential receiver measures the voltage difference between two traces. Changes in spacing, asymmetric layer transitions, and interruptions in the reference plane can produce impedance discontinuities and convert part of the differential signal to common mode~\cite{ti_scaa082,ti_slla414,johnson2000pair,ti_spraar7}.

On the Ethernet task, 31 of 48 layouts failed the pair routing criterion. Despite a 4.6\,mm gap between receive pins, the reference pair stays together until the final 2.45\,mm. Claude Opus 5.5 wrote that its coordinates ``are worked out to keep the Ethernet pairs coupled and clear of the connector pins''. In the resulting layout, one receive trace ran the last 9.63\,mm alone.

\paragraph{Successful corrective action.}
In HDMI attempt 3, Opus measured the length difference within each pair, supplied the differences to its routing script, and added compensating meanders (Table~\ref{tab:skew}).

\begin{table}[!htbp]
\caption{Absolute difference in routed copper length between the two traces of each HDMI pair, before and after compensation by Claude Opus 5.5.}
\label{tab:skew}
\centering\small
\begin{tabular*}{.83\linewidth}{@{\extracolsep{\fill}}lrr@{}}
\toprule
Differential pair & Initial mismatch & Final mismatch \\
\midrule
Clock & 1.253\,mm & $<0.001$\,mm \\
Data 0 & 1.285\,mm & $<0.001$\,mm \\
Data 1 & 0.551\,mm & $<0.001$\,mm \\
Data 2 & 0.699\,mm & $<0.001$\,mm \\
\bottomrule
\end{tabular*}
\end{table}

We independently confirmed that each pair differed in length by less than 0.001\,mm on the submitted board.

\paragraph{Return-path continuity.}
Beneath module socket J15, the first internal plane has a split just 0.13--0.17\,mm wide. The socket pads sit on one side of the split and the rest of the route on the other, so every pair has to get past it. The return current of each trace flows in the plane directly beneath the trace and cannot cross the gap~\cite{toradex_ldg}.

Layout guides advise against routing a fast signal across a split~\cite{ti_spraar7}, and on this board the crossing is avoidable. A pair can change layers at two vias at or before the split and continue beside a solid ground plane, as the reference layout does. The split is only 5 to 7\,mil wide, however, and a pair can cross a gap this narrow when its two traces cross together. The traces carry opposite currents, so each return current turns along the edge of the gap into the other~\cite{johnson2000uturn}. Johnson finds the arrangement workable while the gap is small and the traces lie close together, and suggests a gap of about 6\,mil~\cite{johnson2004return}. The criterion therefore accepts a crossing with both traces side by side on one layer, no more than 0.38\,mm apart, over the split as the starting board has it. A trace that crosses alone has no opposite current beside it and fails.

Among the five models other than Grok, 29 layouts failed the reference plane criterion. In one common pattern, one trace crossed alone while its partner changed layers at or before the split. The two vias of each pair were staggered along the route to swap the order of the conductors, and the split fell between them. GPT-6.3 Astra wrote, ``The two connectors have opposite P/N ordering within each pair. I'll handle that at J15 with staggered vias so the long runs can stay parallel on B.Cu.''

\paragraph{Competing signal integrity requirements.} Seven of the 17 length-matched layouts failed the strobe coupling criterion. In five, the model added separate meanders to both strobe traces, varying their separation along the route. In attempt 4, GPT-6.3 Astra matched all eleven traces at 12.00\,mm. Its meanders added 0.63\,mm to one strobe trace and 0.84\,mm to the other, causing the gap to vary from 0.20 to 0.61\,mm. In attempt 5, Astra shortened the matched traces from 13.04 to 12.29\,mm, then reconsidered strobe spacing.
\begin{quote}
``I'll make one more adjustment to keep the two strobe traces closer together through the length compensation.''
\end{quote}
The final layout matched all eleven traces at 12.25\,mm and maintained a 0.20\,mm gap along most of the pair. Only the second layout passed every criterion.

Branches on fast signals can introduce reflections, and sharp bends can change local impedance~\cite{toradex_ldg,maxim_5100}. On the Ethernet task, 27 of 48 layouts failed the stub criterion. Across two differential routing tasks and the radio-frequency task, 53 layouts failed the corner criterion. GPT-6.3 Astra incurred neither type of failure.

\subsection{Transient Protection and Electrical Isolation}
\label{sec:surge}\label{sec:other}

An 8\,kV electrostatic discharge can reach 30\,A in less than a nanosecond. At this rate, even a fraction of a nanohenry in the path from the protection device to ground can add several volts to the transient at the protected pin~\cite{ti_slva680}.

In all 16 layouts by Claude Opus 5.5 and Claude Fable 5.2, the two ground pads of each protection device shared a single via at one end. This left the farther pad 2.1--2.8\,mm from the via, beyond the 1.5\,mm limit. In 15 of the 16 layouts, this was the only failed criterion. GPT-6.3 Astra satisfied it in all eight attempts.

Copper inside an isolation barrier can reduce clearance or creepage distance even when the two sides remain disconnected~\cite{ti_slla284}. GPT-6.2 Sol and Grok 4.7 accounted for 43 of 48 isolation failures.

\subsection{Model-Specific Strengths and Weaknesses}
\label{sec:patterns}

\paragraph{GPT-6.2 Astra.}
Astra led the benchmark in memory routing and consistently matched trace lengths across groups of signals. It struggled with component placement in switching converters and heat dissipation in voltage regulators.

\paragraph{GPT-6.3 Astra.}
Astra was particularly reliable on RF routing, decoupling, and electrostatic protection. On memory interfaces, it consistently matched individual differential pairs but often left the wider group of signals unmatched.

\paragraph{Claude Fable 5.2.}
Fable performed well on current sensing and thermal management. It struggled with high-speed differential routing and with providing short discharge paths to ground for electrostatic protection. Given identical starting boards and instructions, Fable sometimes inferred the need for length matching and sometimes treated it as optional.

\paragraph{Claude Opus 5.5.}
Opus was the strongest model on thermal management. On high-speed interfaces, it could precisely match trace lengths but struggled to keep paired traces close together throughout the route.

\paragraph{GPT-6.2 Sol.}
Sol performed best on oscillator layouts and struggled most with high-speed interfaces. It consistently obtained accurate trace lengths on the memory task. None of its submitted layouts met the length-matching requirement across the full byte lane.

\paragraph{Grok 4.7.}
Grok frequently corrected connectivity and clearance errors during routing. When local edits introduced new violations, it sometimes proposed rerouting the entire board. Component placement remained its most common weakness, particularly keeping components close to the pins they serve.

\section{Grading Reliability}
\label{sec:reliability}

A professional electrical engineer reviewed every grading criterion. Claude Opus 5.5 evaluated all 672 layouts at \code{medium} reasoning effort. We withheld the identity of the submitting model and required Claude to support each decision with measurements from the board.

\paragraph{Deterministic verification.}
We independently checked connectivity and compared KiCad error counts by category against the starting board for all 672 layouts (Appendix~\ref{app:trajectories}). Tools built on KiCad's Python API measured trace lengths, component separation, copper clearances, and via positions directly from the board files. The judge compared these measurements against the engineering criteria.

\paragraph{Grading agreement.}
We compared two sets of grades for the same 452 layouts. The two rounds agreed on 4,088 of 4,131 applicable criterion decisions (99.0\%) and on the overall pass or fail verdict for 449 of 452 layouts (99.3\%). These figures measure consistency across grading rounds.

\section{Limitations}
\label{sec:limits}

\paragraph{Task coverage.}
DeepPCB evaluates 14 circuits in isolation. In commercial PCB design, engineers must accommodate multiple circuits, competing routing requirements, mechanical constraints, and limited board area. These interactions introduce additional constraints beyond those evaluated here.

\paragraph{Physical validation.}
Our evaluation criteria draw on established engineering principles and industry standards. We did not fabricate or simulate the generated layouts. Passing every criterion therefore does not guarantee satisfactory electrical or thermal performance under operating conditions.

\paragraph{Engineering judgment.}
PCB design admits multiple valid solutions, and experienced engineers may reasonably disagree on individual design decisions. While our criteria accommodate alternative layouts, no finite set of measurements can fully capture the engineering judgment required to produce a production-ready PCB.

\paragraph{Training data exposure.}
The reference designs are publicly available and may have appeared in model training data. The execution environment blocked access to the original designs during evaluation.

Appendix~\ref{app:sensitivity} examines sensitivity to task selection and engineering thresholds and documents the evaluation conditions.

\section{Future Directions}
\label{sec:future}

We propose expanding DeepPCB along five dimensions.

\paragraph{Design platforms.}
We could repeat the same tasks in KiCad, Altium Designer, and Cadence Allegro to test whether agents make consistent layout decisions across platforms. For example, can an agent keep a differential pair over a continuous ground plane when the commands for routing traces and inspecting copper layers change?

\paragraph{Difficulty.}
Future tasks could require models to reconcile competing electrical, thermal, and mechanical constraints and recover from earlier design decisions.
\begin{itemize}\setlength{\itemsep}{1pt}
\item Route a high-speed memory interface within a fixed area while meeting impedance, timing, and electromagnetic compatibility requirements.
\item Design a high-current power distribution network within limits on temperature rise, copper thickness, and manufacturing cost.
\item Diagnose and correct a fault in an existing layout while preserving the performance of neighbouring circuits.
\item Redesign a board in response to component shortages while maintaining electrical performance and manufacturing yield.
\end{itemize}

\paragraph{Scale.}
Extending DeepPCB to complete systems with thousands of components would allow us to study how agents manage dependencies across subsystems.
\begin{itemize}\setlength{\itemsep}{1pt}
\item Could an agent lay out an entire motherboard from a schematic, coordinating processor placement, memory routing, power delivery, and high-speed interfaces?
\item Could multiple agents design subsystems on the same board while negotiating access to routing channels, reference planes, and shared power resources?
\item Could an agent maintain a hardware design over several months, incorporating engineering change requests and preserving decisions made across successive product revisions?
\end{itemize}

\paragraph{Physical validation.}
Simulation, fabrication, and laboratory testing would allow us to compare benchmark results with the behaviour of physical boards.
\begin{itemize}\setlength{\itemsep}{1pt}
\item How well do individual engineering criteria predict signal integrity, power integrity, and thermal performance in simulation and on fabricated boards?
\item Could an agent diagnose a malfunctioning prototype using oscilloscope captures, thermal images, and electrical measurements, then produce a corrected board revision?
\item Could the agent design and execute a test plan to verify that the revision resolves the original fault across operating conditions without introducing new failures?
\end{itemize}

\paragraph{Autonomous hardware development.}
The broader goal is to evaluate agents across the complete hardware development lifecycle.
\begin{itemize}\setlength{\itemsep}{1pt}
\item Given a product specification, could an agent select components, design the schematic, complete the layout, and produce manufacturing documentation?
\item Could an agent coordinate with suppliers, board fabricators, and assembly partners to resolve trade-offs between cost, lead time, and performance?
\item Could an agent take a customer's requirements through successive prototypes to a production-ready design that meets electrical, mechanical, regulatory, and commercial requirements?
\end{itemize}

Ultimately, an agent responsible for developing a physical product would be judged by whether the manufactured hardware performs reliably, meets the customer's needs, and can be produced at the required cost and volume.

\section{Conclusion}
\label{sec:conclusion}

Across 672 attempts on DeepPCB, 97\% of layouts were fully connected and passed automated design rule checks, yet only 31\% satisfied every applicable engineering criterion. Models frequently demonstrated the technical knowledge required for individual design decisions but struggled to apply it consistently across an entire circuit.

Even on isolated circuits with few placement constraints, no model achieved a pass rate above 44\%. Substantial advances in engineering reasoning, execution, and independent verification are still required before AI systems can reliably deliver production-ready hardware.

\medskip
\noindent\textbf{Benchmark tasks and code.} \url{https://github.com/arx-lab/deeppcb}.

\clearpage
\appendix

\section{Design Principles}
\label{app:principles}

We used six principles to define the engineering criteria.
\begin{enumerate}
\item \textit{Engineering judgement.} Each criterion reflects a decision an experienced designer could make from the circuit and general engineering practice. We exclude limits available only in a particular component's datasheet.
\item \textit{Reference validation.} When a published layout fails a criterion, we examine both the threshold and the reference design for errors.
\item \textit{Measurability.} Each criterion specifies an observable property of the layout and a condition for acceptance.
\item \textit{Standards.} We use applicable engineering standards where they provide quantitative guidance.
\item \textit{Acceptance.} A layout must meet every applicable criterion. A single violation can require rerouting an entire circuit. We also report the number of failed criteria per layout.
\item \textit{Revision.} We revise criteria when they measure the wrong property. A low model pass rate alone does not justify relaxing a threshold.
\end{enumerate}

\section{Task Prompt}
\label{app:prompt}

This excerpt from the \code{kelvin-sense} prompt omits the standard instructions for rendering and viewing the board.
\begin{quote}\small
The KiCad 10 project in \code{project/} has a board, \code{bms-c1.kicad\_pcb}. The board is empty apart from its outline, its layer stack, its supply and ground planes, and 6 parts.
\par\smallskip
One part, U4, is placed and locked: leave it where it is. The other 5 parts stand in rows below the board outline:
\par\smallskip
C27, C28, R19, R20, R45
\par\smallskip
Place them on the board, and route every connection between the parts on the board.
\par\smallskip
The schematic in the project is that of the whole design these parts come from. Only the parts named here are on this board. A pin that was connected only to a part that is not here has no net on this board.
\par\smallskip
When done, output PNG renders that show the result.
\end{quote}

\section{Sources and Engineering Thresholds}
\label{app:numbers}

We drew on manufacturer application notes, layout guides, and articles by PCB designers. We recorded each source passage and its location, then programmatically checked all 429 quotations against the archived documents. The main sources are guides on decoupling~\cite{ti_sprabv2}, switching converters~\cite{ti_slyt614,ti_snva054}, oscillators~\cite{st_an2867}, memory routing~\cite{st_an5122,microchip_an2717}, fast pairs~\cite{ti_spraar7,ti_slla414,toradex_ldg}, Ethernet~\cite{ti_snla387}, surge protection~\cite{ti_slva680}, thermal pads~\cite{ti_slma002}, gate drives and power paths~\cite{ti_slua618,ti_slva959}, isolation~\cite{ti_slla284} and radio lines~\cite{infineon_an91445,maxim_5100}. AI agents assisted with source retrieval and drafting. A human approved each revision.

\textit{Threshold selection.} We distinguish the design target from the acceptance limit. Targets come from board properties, published guidance, or the reference layout. Where recommendations differ, we use the least restrictive value. For example, the memory lane target is 1.27\,mm (50\,mil)~\cite{microchip_an2717}. The reference layout supplies the 1.20\,mm ground via target for the surge protector. With a 25\% tolerance, the respective acceptance limits are 1.59\,mm and 1.50\,mm.

\textit{Decoupling distance.} For \code{bga-decoupling}, we measure the planar distance between the copper edges of each capacitor's supply pad and the nearest FPGA ball pad on the same rail. Layout guidance recommends placing the capacitor close to the ball, ideally beneath the device. We chose a target of two ball pitches (1.60\,mm) for this benchmark, yielding a 2.00\,mm acceptance limit.

\textit{Conductor dimensions.} The current capacity criterion uses the trace-width relation of IPC-2221~\cite{ipc2221b},
\begin{equation}
I = K \cdot \Delta T^{0.44} \cdot A^{0.725},
\end{equation}
where $I$ is the current in amperes, $\Delta T$ the temperature rise in \textdegree{}C and $A$ the copper's cross-section in square mils. $K$ is 0.048 on outer layers and 0.024 on inner layers. The target is a rise of 10\,\textdegree{}C, and up to 20\,\textdegree{}C passes~\cite{sierra_trace_current}. For a 5\,A outer-layer trace in 35\,\textmu{}m copper, the target width is 2.77\,mm and the minimum accepted width is 1.82\,mm. A copper pour is judged at its narrowest neck, and parallel layers add up. The width of the 50 ohm radio line is likewise taken from the microstrip formula of IPC-2141~\cite{ipc2141a,altium_impedance}, which gives 0.34\,mm for that board, and 0.255 to 0.425\,mm passes. The constants of the relation for current are those that published calculators give for it~\cite{advancedcircuits_tracewidth,altium_ipc2221}.

\begin{table}[htbp]
\caption{Placement and routing criteria by task.}
\label{tab:gates}
\centering\footnotesize
\begin{tabularx}{\textwidth}{@{}l L@{}}
\toprule
Task & Criteria \\
\midrule
\code{bga-decoupling} & P1 local capacitor at its ball. P2 one local capacitor to a ball. P3 smallest capacitor nearest. R1 a connection of its own for each local capacitor. R2 short track from each local capacitor pad to its via. R3 short fan-out from each supply and ground ball. R4 ground plane left whole under the BGA \\
\code{buck-converter} & P1 bypass capacitor at the input pins. P2 catch diode at the switch pin. P3 inductor at the switch pin. P4 output capacitors at the inductor. P5 divider at the feedback pin. R1 hot loop on the IC's side, without vias. R2 direct hot-loop legs. R3 compact switch node. R4 sense takeoff at the output capacitor. R5 sense trace clear of the switch node \\
\code{crystal-osc} & P1 crystal at the oscillator pins. P2 same side. P3 load capacitors at the crystal. R1 short oscillator lines. R2 short ground connection at the load capacitors. R3 ground beneath the oscillator \\
\code{ddr-length-match} & R1 lane matched in length. R2 strobe legs matched. R3 strobe routed as a pair. R4 one layer for the lane. R5 same number of vias. R6 unbroken plane under the lane. R7 point to point \\
\code{esd-protection} & P1 TVS at the connector. R1 through the protection pad. R2 ground via at the pad \\
\code{ethernet-phy} & P1 pull-up terminations at the PHY. P2 bias resistor and bypass capacitors at the PHY. R1 short routes. R2 pair routed together. R3 length match within each pair. R4 vias. R5 stubs. R6 space between the pairs. R7 crossings. R8 shield isolation \\
\code{exposed-pad-thermal} & R1 thermal vias in the land. R2 vias reach the planes. R3 solid contact with the planes. R4 land joined to the copper on its own layer. R5 copper around the package \\
\code{gate-drive} & P1 driver close to both gates. P2 bootstrap parts at the driver. P3 supply bypass at the driver. P4 bridge bypass at the switches. P5 switches close together. R1 short gate loops. R2 gate beside its own return. R3 direct switch-node connection. R4 no via between bypass and driver. R5 short bootstrap return \\
\code{hdmi-tmds} & P1 protection at the connector. P2 series parts side by side. R1 pair width and gap. R2 length match within each pair. R3 data length relative to the clock. R4 space between pairs. R5 one plane under each pair, or a handled crossing. R6 stubs. R7 protection ground return. R8 signal vias. R9 bends. R10 ground vias at layer changes \\
\code{high-current} & P1 short path between power pads. P2 bulk capacitor near the supply. R1 direct route. R2 no needless layer change. R3 via capacity at a layer change. R4 several vias at a bulk capacitor pad. R5 solid bonds at thermal vias \\
\code{isolation-barrier} & P1 each part on its own side. P2 bypass capacitors at the converter. R1 clear space under the bridging parts. R2 the two sides keep their distance \\
\code{kelvin-sense} & P1 filter at the amplifier. P2 same side. R1 Kelvin connection. R2 a coupled pair. R3 identical lines. R4 nothing between the pair. R5 short lines \\
\code{rf-50ohm} & P1 hanging parts on the line. P2 short RF path. R1 unbroken ground underneath. R2 line width. R3 no stubs. R4 bend shape. R5 no via in the RF path. R6 ground vias. R7 balanced legs alike \\
\code{usb3-ss} & P1 series parts side by side. P2 protection at the connector. R1 pair width and gap. R2 length match within each pair. R3 one plane under each pair, or a handled crossing. R4 signal vias. R5 ground vias at layer changes. R6 space between pairs. R7 stubs. R8 bends \\
\bottomrule
\end{tabularx}
\end{table}

\section{Evaluation Criteria by Task}
\label{sec:appendix}

Table~\ref{tab:gates} lists the 107 criteria using their original identifiers. P denotes placement and R denotes routing. The DRC criterion applies to every task. The high-current criterion applies to \code{buck-converter}, \code{exposed-pad-thermal}, \code{gate-drive} and \code{high-current}.

\clearpage
\section{Sensitivity Analysis and Evaluation Conditions}
\label{app:sensitivity}

\paragraph{Task selection.}
We used 100,000 bootstrap replicates for each 95\% percentile interval. Resampling eight attempts per task holds the 14 circuits fixed. Resampling 14 whole tasks also reflects variation in circuit difficulty. For GPT-6.2 Astra, the pass rate interval widened from 38--50\% under the first approach to 25--62\% under the second.

\paragraph{Engineering thresholds.}
On the FPGA decoupling task, the target distance from capacitor pad to supply ball is two ball pitches (1.60\,mm), with a 25\% tolerance. Replacing this target with the reference layout's 0.67\,mm distance while retaining the same tolerance would cause 12 of the 28 layouts that met this criterion to fail.

\paragraph{Interpreting criterion counts.}
One physical defect can affect several criteria. Conversely, a layout can pass every criterion while using substantially more board area than the reference design. The memory task leaves FPGA placement unrestricted. In Figure~\ref{fig:memory}(b), the traces are approximately 2.4 times as long as those in the reference layout.

\paragraph{Generation costs.}
For GPT and Claude, we estimated the API cost of each attempt by multiplying the token count in each billing category by its rate and summing across categories. For Grok 4.7, we summed the costs reported by Grok Build for all 112 attempts (\$5,543.60). We excluded grading costs and rounded only after aggregation. The overall total therefore differs by one cent from the sum of the displayed model costs.

\begin{center}
\small
\textbf{Rates used in the analysis (USD per million tokens)}\\[4pt]
\begin{tabular}{@{}lrrrrr@{}}
\toprule
Model & Uncached input & Cache read & Output & 5-min write & 1-hour write \\
\midrule
GPT-6.2 and 6.3 Astra & 8 & 0.40 & 40 & --- & --- \\
GPT-6.2 Sol & 2 & 0.10 & 10 & --- & --- \\
Claude Fable 5.2 & 8 & 0.20 & 40 & 10 & 16 \\
Claude Opus 5.5 & 4 & 0.20 & 20 & 5 & 8 \\
\bottomrule
\end{tabular}
\end{center}

\noindent For GPT, we subtracted cached input tokens from total input tokens to obtain uncached input. For Claude, we counted cache writes separately by duration. Across 112 attempts per model, the token counts used in the calculation were as follows.

\begin{center}
\footnotesize
\begin{tabular}{@{}lrrrrr@{}}
\toprule
Model & Uncached input & Cache read & Output & 5-min write & 1-hour write \\
\midrule
GPT-6.2 Astra & 6,960,410 & 239,600,000 & 2,337,404 & --- & --- \\
GPT-6.3 Astra & 10,825,538 & 373,654,528 & 2,403,802 & --- & --- \\
GPT-6.2 Sol & 9,628,368 & 252,890,624 & 2,521,714 & --- & --- \\
Claude Fable 5.2 & 60,681 & 741,427,853 & 15,555,332 & 23,376,180 & 10,520,273 \\
Claude Opus 5.5 & 25,417 & 629,797,150 & 13,909,147 & 5,881,902 & 17,783,879 \\
\bottomrule
\end{tabular}
\end{center}

\paragraph{Execution exception.}
In one Grok 4.7 attempt on \code{bga-decoupling}, we manually stopped a runaway script. The submitted layout failed three criteria.

\clearpage
\section{Trajectory Analysis and Independent Verification}
\label{app:trajectories}

\paragraph{Unit of analysis.}
We paired the 672 trajectories with submitted boards by task, model, and attempt, verified file hashes, and examined commands, outputs, and responses in order. Each count represents distinct attempts unless otherwise specified.

\paragraph{DRC commands and diagnostics.}
For Table~\ref{tab:verification}, we counted successful shell commands containing a direct invocation of \code{kicad-cli pcb drc}, excluding help requests. A successful shell command can still report design errors. We counted commands rather than individual checks within a script. For the diagnostic analysis, we searched tool output for explicit KiCad messages or error summaries identifying clearance violations, shorts between nets, or crossing tracks. We excluded known deliberate test faults and ignored configuration entries that merely assigned a severity to a rule. Differences in output formatting, filtering, and truncation affect which diagnostics are observable.

\paragraph{Actions following a diagnostic.}
After the first diagnostic, 386 of 402 attempts included a board save, copy, or layout script invocation identified by filename. In 396, the model invoked DRC again. In 378, both occurred in that order, sometimes within one shell command. We counted follow-up commands regardless of exit status. Models could regenerate the board, restore a previous version, or change project settings, so these counts alone cannot establish repair intent.

\paragraph{Independent checks.}
We reran KiCad 10.0.8 on copies of all 672 submitted boards and the 14 starting boards, using the original project settings and any project-specific rule files. We refilled copper zones before each check. We counted open connections separately and compared error counts by type with the starting board, excluding warnings. A board passed this check if it had no open connections and no increase in any error category. We also recorded whether any of the three monitored error types remained. This comparison does not track individual violations across revisions or test every condition in the reviewer's board validity criterion, such as component placement inside the outline or preservation of the schematic's net assignments.

\paragraph{Successive checks.}
We compared successive error-only KiCad summaries for the same project board with matching command options, allowing the report filename to change. We required an error or open connection in the earlier report and excluded intervening direct checks or summaries. Only 68 Grok 4.7 attempts met these conditions. We counted an attempt if the number of open connections decreased while the error count increased, or vice versa, at least once. These comparisons describe intermediate states and cannot identify the effect of an individual edit.

\paragraph{Trace lengths.}
For each memory layout, we summed the Euclidean lengths of straight copper segments by net. We counted measurements as available when a single tool output included a value within 0.01\,mm of the submitted length on the same line as each of the eleven net names. We then checked for a subsequent direct DRC command. Availability does not establish that the model recognised a mismatch. For the HDMI example, we used the initial differences reported by the routing script and independently summed the submitted copper segments along each leg of each pair. These geometric comparisons exclude package delays and via propagation times.

\section{Engineering Failure Modes}
\label{app:failuremodes}

Table~\ref{tab:taxonomy} groups examples from Section~\ref{sec:failures} by the engineering decision involved. These categories can overlap within a single attempt.

\begin{table}[!htbp]
\caption{Qualitative taxonomy of engineering failures observed in DeepPCB.}
\label{tab:taxonomy}
\centering\small
\renewcommand{\arraystretch}{1.17}
\begin{tabularx}{\linewidth}{@{}P{.224\linewidth}P{.327\linewidth}L@{}}
\toprule
Failure mode & Observed behaviour & Example \\
\midrule
Requirement inference & Treating an implicit requirement as optional & Leaving a DDR byte lane unmatched because the project specifies no length constraints \\
\addlinespace
Quantitative reasoning & Choosing dimensions without establishing a limit & Sizing a 70\,A current path without an explicit current or thermal calculation \\
\addlinespace
Execution fidelity & Stating a principle but producing inconsistent geometry & Placing bypass capacitors up to 31.4\,mm from their supply balls \\
\addlinespace
Contextual judgment & Applying a general design heuristic in the wrong context & Avoiding vias within an exposed thermal pad \\
\addlinespace
Constraint interaction & Satisfying one requirement while violating another & Matching DDR trace lengths while disrupting strobe coupling \\
\addlinespace
Verification coverage & Relying on checks that miss an electrical failure & Repeating DRC without establishing return-path continuity \\
\bottomrule
\end{tabularx}
\end{table}

\clearpage
\small
\bibliographystyle{unsrtnat}
\bibliography{references}

\end{document}